\documentclass[11pt]{article}
\usepackage[utf8]{inputenc}
\usepackage[T1]{fontenc}
\usepackage{lmodern}
\usepackage[margin=1in]{geometry}
\usepackage{amsmath,amssymb,amsthm}
\usepackage{booktabs,array,microtype,graphicx,float,placeins,needspace}
\usepackage[numbers,sort&compress]{natbib}
\usepackage{xcolor}
\usepackage{hyperref}
\usepackage{newfloat}
\newtheorem{proposition}{Proposition}
\DeclareFloatingEnvironment[fileext=loa,listname={List of Algorithms},name=Algorithm,placement=tbp]{paperalgorithm}
\hypersetup{colorlinks=true,linkcolor=blue!45!black,citecolor=blue!45!black,urlcolor=blue!55!black,pdfauthor={Jize Li, Yihua Xu, Jiani He, Yan Lyu, You Lin, Shangjing Tang, Yidan Hu, Rubing Qiang},pdftitle={Avoiding Repeated Optimization in Conformal Inventory Planning}}
\providecommand{\doi}[1]{\href{https://doi.org/#1}{\nolinkurl{doi:#1}}}
\newcommand{\SPSeriesCount}{10}
\newcommand{\SPReviewCount}{20}
\newcommand{\SPLowerCostSeriesCount}{9}
\newcommand{\SPIncreaseCount}{8}
\newcommand{\SPCostPctReduction}{20.5}
\newcommand{\ICRealExcludedProducts}{1083}
\newcommand{\ICAllocPairChanged}{112}
\newcommand{\ICAllocPairMembers}{140}
\newcommand{\SubmissionNinetyNineNaiveEndpointSpeedup}{2.55}
\newcommand{\SubmissionNinetyNineNaiveRankSpeedup}{2.19}
\newcommand{\SubmissionNinetyNineRankSlowdownEndpointPercent}{16.01}
\newcommand{\SubmissionNinetyNineEligible}{65}
\newcommand{\SubmissionNinetyNineGISShare}{0.800}
\newcommand{\SubmissionNinetyNineCostShare}{0.710}
\newcommand{\SubmissionNinetyNineCostTies}{12}
\newcommand{\SubmissionOneNinetyNineNaiveEndpointSpeedup}{3.28}
\newcommand{\SubmissionOneNinetyNineNaiveRankSpeedup}{2.61}
\newcommand{\SubmissionOneNinetyNineRankSlowdownEndpointPercent}{25.70}
\newcommand{\SubmissionOneNinetyNineEligible}{129}
\newcommand{\SubmissionOneNinetyNineGISShare}{0.805}
\newcommand{\SubmissionOneNinetyNineCostShare}{0.705}
\newcommand{\SubmissionOneNinetyNineCostTies}{24}
\newcommand{\GISContextCount}{315}
\newcommand{\GISClassCount}{7}
\newcommand{\FinalNominalGrids}{99, 199, 399 and 799}
\newcommand{\FinalEligibleCounts}{65, 129, 259 and 519}
\newcommand{\NotesSmallCalls}{390}
\newcommand{\NotesLargeCalls}{774}
\newcommand{\NotesReducedCalls}{42}
\newcommand{\NotesTraceSpeedupMin}{3.31}
\newcommand{\NotesTraceSpeedupMax}{9.88}
\newcommand{\ReviewEndpointSpeedupOne}{3.22}
\newcommand{\ReviewEndpointSpeedupSix}{1.91}
\newcommand{\WindowSensitivityShortCap}{56}
\newcommand{\WindowSensitivityLongCap}{112}
\newcommand{\WindowSensitivityGrid}{99}
\newcommand{\WindowSensitivityCommon}{65}
\newcommand{\WindowSensitivityShortClasses}{7}
\newcommand{\WindowSensitivityLongClasses}{25}
\newcommand{\WindowSensitivityShortSpeedup}{2.82}
\newcommand{\WindowSensitivityLongSpeedup}{1.40}

\title{Avoiding Repeated Optimization in Conformal Inventory Planning}
\author{Jize Li\textsuperscript{\ensuremath{\dagger},*}, Yihua Xu\textsuperscript{\ensuremath{\dagger}}, Jiani He, Yan Lyu,\\ You Lin, Shangjing Tang, Yidan Hu, Rubing Qiang\\[0.7em]
\normalsize Independent Researchers\\[0.35em]
\small \href{mailto:jizel@bu.edu}{jizel@bu.edu}; \href{mailto:yxu442@gmail.com}{yxu442@gmail.com}; \href{mailto:jianihe@alum.mit.edu}{jianihe@alum.mit.edu}; \href{mailto:lyu.yan@northeastern.edu}{lyu.yan@northeastern.edu}\\
\small \href{mailto:yl2356@cornell.edu}{yl2356@cornell.edu}; \href{mailto:st787@cornell.edu}{st787@cornell.edu}; \href{mailto:lenahu823@gmail.com}{lenahu823@gmail.com}; \href{mailto:rubing.qiang@gmail.com}{rubing.qiang@gmail.com}\\[0.5em]
\small \textsuperscript{\ensuremath{\dagger}}Jize Li and Yihua Xu contributed equally and share first authorship.\\
\small \textsuperscript{*}Corresponding author.}
\date{}
\begin{document}
\raggedbottom
\maketitle
\begin{abstract}
Selecting an asymmetric conformal interval for inventory planning can be computationally redundant: a finite calibration pool maps many nominal tail allocations to the same residual ranks, interval paths, and ultimately controller inputs. We formalize when that redundancy can be reused without changing the original finite-grid selection. Endpoint groups candidates after their interval paths are constructed, whereas Rank-first groups complete residual-rank paths before constructing representative endpoints. Neither method treats matching intervals alone as sufficient; a rollout is shared only after the complete controller inputs agree, which preserves decisions and costs under deterministic control. We further certify generalized interval score (GIS) selection with label-specific weights, numerical exclusion bounds, and bitwise equality checks, thereby retaining the minimum, every minimizing label, and the prescribed tie-breaking winner under the stated conditions. In M5 replays, Endpoint reduces controller calls from \NotesSmallCalls\ and \NotesLargeCalls\ to \NotesReducedCalls, with process speedups of \SubmissionNinetyNineNaiveEndpointSpeedup$\times$ and \SubmissionOneNinetyNineNaiveEndpointSpeedup$\times$; Rank-first is slower because path grouping adds overhead. Certified scoring is faster on the three larger M5 grids, whereas equality reuse is most useful in synthetic zero-penalty full ties. Shared-capacity experiments also show the limit of reuse: distinct supported intervals can produce different allocations. These are computational equivalence results, not new coverage guarantees, and the operational evidence remains simulation-based.
\end{abstract}
\section{Introduction}

Forecast-driven inventory planning turns demand uncertainty into a sequence of ordering decisions. Asymmetric conformal intervals are attractive in this setting because the upper and lower tails can reflect different operational consequences: for total miscoverage $\alpha$, an upper-tail share $s$ assigns $\alpha s$ and $\alpha(1-s)$ to the two tails. Selecting $s$, however, can be computationally expensive when every candidate interval triggers a fresh optimization and a new sequence of inventory-state updates.

The source of redundancy is the finite calibration pool. Each endpoint is an order statistic of directional forecast residuals, so many nominal values of $s$ can request the same residual ranks. Across forecast contexts, repeated rank pairs can induce identical interval paths and identical inputs to the inventory controller. A nominally fine tuning grid may therefore contain far fewer distinct optimization problems than labels, and evaluating every label separately can repeat an entire rollout.

This redundancy is useful only if reuse preserves the original selection problem. Identical intervals do not by themselves establish equivalent rollouts: candidates must also share forecasts, initial inventory and pipeline, costs, demand paths, and execution settings. Under equality of these complete inputs and deterministic control, subsequent states, decisions, and costs agree by induction. The distinction separates a computational equivalence certificate from any claim about conformal coverage or statistical validity.

\begin{figure}[!htbp]
\centering
\includegraphics[width=.99\textwidth]{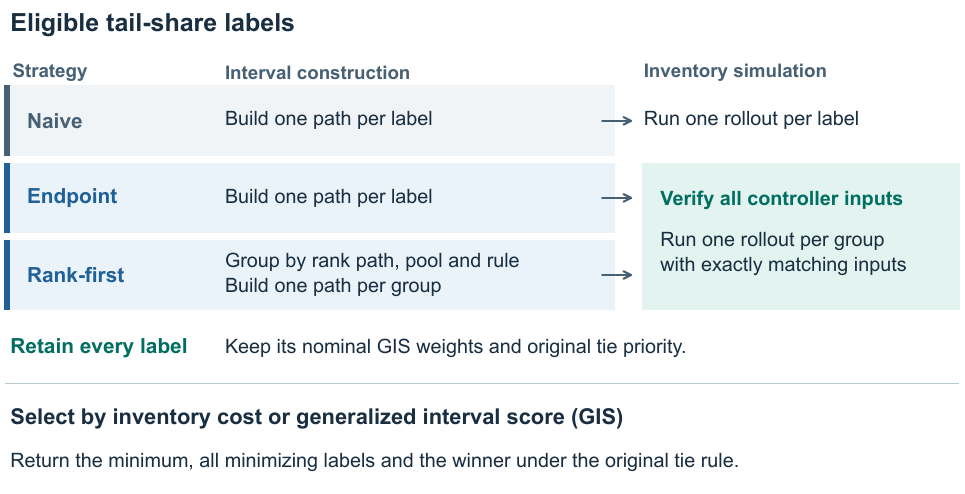}
\renewcommand{\figurename}{Figure}
\caption{Candidate-reduction workflow for Naive, Endpoint and
Rank-first with exact input verification and preservation
of selection results. OpenAI Codex assisted with visual
formatting only.}
\label{fig:reduction-overview}
\end{figure}

We develop two complementary reuse strategies. Endpoint constructs every interval path and then groups candidates whose complete controller inputs agree. Rank-first first groups complete residual-rank paths and their shared calibration inputs, then constructs representative endpoints. As Figure~\ref{fig:reduction-overview} illustrates, both methods retain the original nominal labels even when several labels share one rollout.

\FloatBarrier

Retaining labels is essential because computational equivalence does not make candidates statistically interchangeable. The generalized interval score (GIS) combines interval width with tail penalties whose weights depend on $s$; collapsing labels can therefore change the minimum, the set of minimizers, or the prescribed tie-breaking winner. Our certified scoring procedure preserves each label's weights and priority, excludes a label only when a numerical bound proves it strictly worse than an evaluated incumbent, and reuses a score only under a bitwise equality certificate.

The contributions are threefold:

\begin{itemize}
\item We connect the finite-rank geometry of asymmetric conformal intervals to repeated interval paths and inventory-controller inputs, while distinguishing computational reuse from statistical coverage.

\item We give Endpoint and Rank-first algorithms for verified rollout reuse and combine them with label-specific certified GIS scoring. Under the stated shared-input and numerical conditions, the framework preserves the original minimum, every minimizing label, and the prescribed winner.

\item We compare Naive, Endpoint, and Rank-first in M5 replays, quantify scaling with the number of series, identify when scoring certificates repay their overhead, and show with shared capacity that distinct supported intervals can still change operational decisions.
\end{itemize}

\section{Related Work}

Directional conformal intervals obtain endpoints from calibrated residual ranks \cite{AngelopoulosBates2023,LinussonJohanssonLofstrom2014}. Wang~\cite{Wang2026TailAllocation} characterizes which allocations a finite pool can support. Dronavajjala~\cite{Dronavajjala2026Switching} studies when a change in calibrated uncertainty alters an action. We connect these two links by asking when repeated rank and endpoint paths allow an inventory rollout to be reused. For a deterministic controller, equality of its complete inputs is sufficient. Related work covers quantile calibration, online adaptation and conformal optimization \cite{RomanoPattersonCandes2019,GibbsCandes2021,PatelRayanTewari2024,CortesGomezEtAl2025,AngelopoulosEtAl2024ConformalRiskControl}, with finite-rank constraints also appearing in cloud SLA risk allocation \cite{XuEtAl2026JointSLA}.

Exact conformalization reduces refitting as the candidate response varies: Lei follows the piecewise-linear lasso path, and Li extends path-following to other models \cite{Lei2019ExactLasso,Li2024GeneralizedExact}. Parameterized convex optimization reuses the mapping from parameters to problem data \cite{AgrawalEtAl2019Layers}. We instead fix the forecasts and residual pools, reuse complete inventory trajectories when controller inputs match, and retain each label's GIS weights. Robust inventory and decision-focused prediction motivate the downstream objective \cite{BertsimasThiele2006,ElmachtoubGrigas2022}. Other work provides context on interval forecasting and supply chains \cite{wu2026eua,FangEtAl2026Alliance}, bounded risk approximation \cite{LinRuszczynski2023IntegratedDistance}, and structural preservation in choice models \cite{WangEtAl2026StructuralChoice}.

Floating-point filters use cheap tests before refining unresolved cases \cite{Shewchuk1997Predicates,BartelsEtAl2023Filters}, drawing on rounding-error analysis \cite{Rump2012Summation}. Gap Safe and grouped screening certify exclusions in sparse learning \cite{NdiayeEtAl2017GapSafe,HerzetDremeau2018Joint,HerzetDorfferDremeau2019Gather}. CALQA uses mergeable summaries to shortlist forecast ensembles for row-level rechecking and also compares with exact pruning for calibrated width \cite{LiuEtAl2026CALQA}. Our target is the output of a specified floating-point GIS scorer. Under the stated numerical conditions, GIS-specific bounds certify block exclusions and bitwise checks certify score equality. This preserves the minimum, every minimizing label and the prescribed winner on the eligible grid. Selection validity and tuning bias concern the statistical consequences of choosing a candidate \cite{YangKuchibhotla2025Selection,ZengEtAl2025TuningBias}.

\section{Problem Formulation}
\label{sec:model}

We select how a conformal interval's error budget is divided between its tails in a rolling inventory system. Fixed forecasts and past errors produce candidate intervals and controller scenarios. Candidates are compared by interval score or inventory cost. Allocations remain fixed during evaluation, while residual updates may change intervals.

\subsection{From calibration errors to interval endpoints}

A \emph{forecast context} identifies series $i$, origin $t$, target date and horizon $\tau$. Observed demand $y$ and forecast $\hat y_{i,t,\tau}$ give directional residuals $e_L=\max(\hat y-y,0)/c_i$ and $e_U=\max(y-\hat y,0)/c_i$, with training scale $c_i=\max\{\text{mean demand}_i,1\}$. Candidates share ordered pools of size $n$ within each context.

For error budget $\alpha$, upper-tail share $s\in(0,1)$ assigns fractions $s$ and $1-s$ above and below the interval. The requested ranks are
\begin{equation}
\alpha_U=\alpha s,\quad\alpha_L=\alpha(1-s),\quad
k_j=\lceil(n+1)(1-\alpha_j)\rceil,\quad j\in\{L,U\}.
\label{eq:rank}
\end{equation}
When rank $k_j$ exists, correction $Q_j=e_{j,(k_j)}$ gives endpoints $L=\max\{0,\hat y-c_iQ_L\}$ and $U=\hat y+c_iQ_U$ \cite{AngelopoulosBates2023,LinussonJohanssonLofstrom2014}. A candidate is \emph{rank supported} when $k_L,k_U\le n$ in every context.

The static allocation setting corresponds to an adaptive conformal inference step size of $\gamma=0$. Each comparison uses one declared correction rule and finite valid intervals.

For unavailable ranks,\nobreak\hspace{0.50em}\emph{rank-only} admits only supported candidates. \emph{Standard+\allowbreak support} intersects the standard infinite correction with $[0,\infty)$, making a missing lower rank usable as $L=0$ when $U$ is finite but excluding a missing upper rank. \emph{Rank clipping} substitutes $\min(k_j,n)$. The recorded request, support status and correction rule define the candidate.

\subsection{From intervals to inventory orders}

At each review, orders $q_j\ge0$ are planned over $H\in\{14,7\}$ days at offsets $o_j\in\{0,7,14,\ldots\}\cap[0,H)$ with lead time $\ell=3$. Let $x_0$ be net inventory, $p_d$ committed arrivals and $D_{v,1:H}$ scenario demand. For every scenario $v$, the inventory balances start from $I_{v,0}-B_{v,0}=x_0$. For rates $h,b>0$ and robust weight $\rho\in[0,1]$, inventory $I_{v,d}\ge0$ and backlog $B_{v,d}\ge0$ satisfy
\begin{align}
I_{v,d}-B_{v,d}&=I_{v,d-1}-B_{v,d-1}+p_d
 +\sum_{j:o_j+\ell=d}q_j-D_{v,d},\\
C_v&=\sum_{d=1}^{H}(hI_{v,d}+bB_{v,d})+2bB_{v,H},\\
\min_{q,I,B,z}\quad &(1-\rho)C_{\rm nominal}+\rho z,
\qquad z\geq C_v\quad\text{for all }v.
\label{eq:rolling-lp}
\end{align}
Planned orders are common across scenarios, while inventory and backlog are scenario specific. With $\rho=1$, $z$ is the largest scenario cost.

Replays use $h=1$, $b=9$, $\rho=1$ and no capacity constraint. They implement only $q_0$, then replan from the updated state while retaining pipeline orders. A \emph{rollout} repeats this process through evaluation.

The five scenarios are nominal, all lower, all upper, lower block and upper block. Block paths use endpoints within one seeded seven-day block and nominal demand elsewhere; this is not the full endpoint box. Series-origin seeds are shared. Ties minimize robust objective, total orders, then review-position-weighted orders $(1,2,\ldots)$. Appendix~\ref{app:execution-contract} gives execution details.

\subsection{How candidates are scored}

The generalized interval score (GIS) combines width with penalties below and above the interval:
\begin{equation}
G_s(y,L,U)=(U-L)+\frac{(L-y)_+}{\alpha(1-s)}+
\frac{(y-U)_+}{\alpha s}.
\label{eq:gis}
\end{equation}
Here $(z)_+=\max(z,0)$ and lower is better. Share-dependent penalties mean identical endpoints can receive different GIS values. Proper scoring concerns specified quantile targets \cite{GneitingRaftery2007}.

The alternative is selection-period inventory cost. Per-series holding, backlog and terminal costs are divided by total demand (at least one) and averaged equally. Width uses training scale; M5 GIS remains in demand units. Both objectives precede testing.

\paragraph{From endpoints to actions.}
A single-period model isolates this mechanism. For inventory position $x$, the minimax target and order are
\begin{equation}
q^*=\frac{bU+hL}{b+h},\qquad a^*=\max\{0,q^*-x\}.
\label{eq:target-action}
\end{equation}
Under Proposition~\ref{prop:absorption}, distinct endpoint pairs give distinct targets; a common state absorbs the difference precisely when both orders are zero.

A total tie order fixes label priority. Selection returns the minimum, all minimizers and the first by this order. Naive evaluates every eligible label.

\section{Rank-Aware Candidate Reduction}
\label{sec:reduction}

We reduce controller rollouts (Figure~\ref{fig:reduction-overview}) and GIS evaluations (Algorithm 2). For a finite grid $\mathcal C$ with eligible subset $\mathcal A$, rollout reuse requires identical controller inputs. Scoring retains the weights, identity and tie priority of each label, including distinct labels with the same share.

\subsection{Which candidates repeat the same computation?}

Both requested residual ranks in Eq.~\eqref{eq:rank} exist in a pool of size $n$ precisely when
\begin{equation}
\frac{1}{\alpha(n+1)}\leq s\leq1-\frac{1}{\alpha(n+1)},
\label{eq:feasible-band}
\end{equation}
provided $\alpha(n+1)\geq2$ \cite{Wang2026TailAllocation}; in particular, $s=.90$ at $\alpha=.10$ requires $n\ge99$.

For $s\in(0,1)$, rank clipping gives $\max\{1,\lceil\alpha(n+1)\rceil-1\}$ attainable upper ranks: five, two and one at $n=56$ for $\alpha=.10,.05,.01$, respectively.

Complete \emph{rank}, \emph{endpoint} and \emph{rolling action paths} record requested ranks by context, corresponding intervals and implemented $q_0$ orders by product and review. Their indices differ because multiple contexts can inform one review.

Let $M_{\rm grid}$ count labels and $K_{\rm grid}$, $K_{\rm end}$ and $K_{\rm act}$ count distinct rank, endpoint and action paths. Under common inputs and deterministic control, supported grids satisfy
$K_{\rm act}\leq K_{\rm end}\leq K_{\rm grid}\leq M_{\rm grid}$.
Residual ties and the zero lower bound can merge rank paths into endpoints; control can further merge endpoints into actions. Eligibility uses every realized pool size.

\subsection{Reuse the rollout, retain the candidate labels}

Endpoint constructs all intervals before grouping controller inputs. Rank-first groups complete rank paths with common pools and correction rules before constructing representative intervals. Both verify complete controller inputs before reuse.

Labels are \emph{controller-input equivalent} only when forecasts, scenarios, initial state and pipeline, costs, horizon, capacity, seeds and execution settings agree exactly. Hash matches receive content checks. Determinism then preserves orders and states; equal first orders alone do not.

Algorithm 1 combines reuse with label-specific scoring. The \emph{Reference scorer} is the original floating-point GIS routine whose output is preserved.

Full protection first forms class aggregates and preliminary member scores, then recomputes every eligible score with the Reference before applying the original selection rule. Direct exhaustive scoring evaluates the Reference without this preliminary aggregation.

\par\vspace{\baselineskip}
\noindent
\textbf{Algorithm 1: finite grid rank and endpoint reduction}\par
\textit{Input:} grid, correction rule, common inputs, total tie order and scoring mode.
\begin{enumerate}
\item Validate inputs and record requested ranks and support before correction. Apply the declared correction and eligibility rules.
\item For Rank-first, group complete rank paths, pools and correction rules, then construct representative endpoints. For Endpoint, construct each interval path first. In either case, merge complete controller inputs only after exact content checks.
\item Run one trajectory per verified class from the common initial state. Retain its outcomes and failure records.

\item Evaluate eligible labels using the original scorer or certified scoring (Algorithm 2). Full protection evaluates every Reference score.

\item Recover all minimizing labels and apply the original tie order. Return the selected labels, objectives, paths and reuse mappings.
\end{enumerate}

\subsection{Score the original labels after rollout reuse}

Controller-input classes share inventory cost, but share-dependent GIS weights require retaining every eligible label.

A \emph{scoring-input class} $E$ groups labels with identical ordered contexts, endpoints, outcomes, series groups, weights, mask, scales, aggregation, objective, units and $\alpha$. Thus the forecast and tuning populations are separate scoring problems.

For demand-unit GIS with static shares and share-independent normalized weights $\omega_t$, collect width and tail misses once per class:
\begin{equation}
D_E=\sum_t\omega_t(U_t-L_t),\quad A_E=\sum_t\omega_t(L_t-y_t)_+,\quad B_E=\sum_t\omega_t(y_t-U_t)_+.
\label{eq:gis-aggregates}
\end{equation}
Each member uses $G_E(s)=D_E+A_E/[\alpha(1-s)]+B_E/(\alpha s)$. The original nested averaging and component-wise scale placement are retained.

Because rearrangement changes floating-point order, Section~\ref{sec:certified-selection} bounds the Reference before omitting evaluations.

\begin{proposition}[Path and objective preservation]
\label{prop:preservation}
\hspace{.25em}Fix a static grid and its total tie order. Assume complete common inputs as specified above, deterministic control, exogenous demand, common forecast and residual updates driven only by demand, and fixed objective evaluation. Then class members share actions, states and costs. Retaining class costs and all eligible GIS minimizers preserves minima, full ties and selected labels under the original total order.
\end{proposition}
\begin{proof}
Equal inputs give equal first orders. Equal arrivals and demands then give equal next states. Induction preserves rollouts and costs. For objective $f$, $\min_{c\in\mathcal A}f(c)=\min_{E:E\cap\mathcal A\ne\varnothing}\min_{c\in E\cap\mathcal A}f(c)$. Eligible minimizers and their total order preserve ties and labels. Cost is class constant; GIS weights are member specific.
\end{proof}

\subsection{Certify which GIS evaluations can be skipped}
\label{sec:certified-selection}

Let $R(s)$ be the Reference score. A label is skipped only if certified worse than an evaluated label or bitwise equal to an evaluated representative, preserving minima, ties, winner and score bits.

\paragraph{Bounds and blocks.}
An \emph{enclosure} is an interval guaranteed to contain the floating-point score $R(s)$, not merely real-arithmetic GIS. A \emph{block} contains labels ordered by share. Its queue \emph{key} is a valid lower bound on their scores, and best is the lowest evaluated score.

A block is excluded only when its valid bound satisfies $L_B>\text{best}$. Equality cannot justify exclusion because the block may contain a tied minimizer. Unresolved blocks are split or evaluated according to Algorithm 2.

For extreme shares $s_-,s_+$ in a block $B$, Appendix~\ref{app:screening-proof} constructs nonnegative exact rational coefficients such that
\begin{equation}
L_B=\max\{0,C_w^-+C_a^-/d_L(s_-)+C_b^-/d_U(s_+)-3\delta\}\le R(s),\quad s\in B,
\label{eq:block-separable}
\end{equation}
where $d_L,d_U$ are rounded nominal denominators and $\delta=2^{-1074}$. The coefficients bound the Reference's rounded widths, misses and subsequent arithmetic; separate denominator extremes cover gapped or repeated shares.

The \emph{Tangent} variant uses a rational tangent below an auxiliary convex lower envelope; convexity concerns the bound, not $R(s)$. Appendix~\ref{app:screening-proof} gives both constructions.

\paragraph{When the certificates apply.}
Certification assumes binary64 round-to-nearest, gradual underflow, static equal-series scoring, unit weights and scales, and complete rows. The Reference uses once-rounded denominators, specified row operations, within-series Kahan accumulation and an equal-series mean. Appendix~\ref{app:screening-proof} gives the contract. Unsupported inputs use the Reference or retain its errors.

\begin{paperalgorithm}[!tbp]
\normalsize
\textbf{Algorithm 2: certified finite grid scoring}\par
\textit{Input:} eligible labels, complete scoring inputs and total tie order.
\begin{enumerate}
\item Validate the classes and sort their shares. Place root blocks in a priority queue ordered by the smallest key, with a fixed secondary order. Initialize best to $+\infty$ and an empty list of saved scores. Repeat steps 2--4 until the queue is empty.
\item Remove the block with the smallest key. If its valid key is strictly greater than best, exclude it and return to step 2.
\item If the block has several members, split it at the member-index midpoint, enqueue both children and return to step 2. For an unchecked singleton, attempt its full enclosure once and mark it checked. If the key increases, reinsert it globally and return to step 2. A checked singleton proceeds without another strengthening attempt.
\item For a singleton that was neither excluded nor reinserted, call the Reference once, save its score and update best by strict numerical comparison. Return to step 2.
\item Recover the minimum and all minimizing labels from saved scores. Apply the original total tie order and return the winner with its score bits.
\end{enumerate}
\end{paperalgorithm}

\begin{proposition}[Exact selection preservation]
\label{prop:hierarchical-preservation}
\hspace{.25em}Fix a nonempty finite eligible set, its total tie order and finite, traversal independent $R(s)$. Assume valid block keys, with original scorer fallback otherwise. Then Algorithm 2 terminates and preserves exact selection, also with the certified equality extension below.
\end{proposition}
Appendix~\ref{app:selection-proof} proves termination and preservation, including the equality extension.

\paragraph{Optional equality tests: after step 2, before step 3.}
The +Trace and +zero variants test each surviving guarded root once before splitting. A \emph{certified alias} maps an unscored label to an evaluated representative whose score is certified to have the same bit representation. Success returns to step 2 without splitting; failure proceeds to step 3. Descendant blocks are not tested.

\emph{Trace} compares rounded tail-quotient arrays at extreme shares; equality and monotonicity certify identical bits. \emph{Zero penalty} requires zero rounded penalty numerators. An unsuccessful test supplies no equality certificate, so evaluation continues through the base algorithm. Appendix~\ref{app:selection-proof} covers tie priority, signed zero and winner bits.

Output distinguishes Reference evaluations, aliases and bound exclusions. Materializing all scores evaluates every member, including aliases, and is excluded from selection-only timing.

\subsection{Where the computational savings arise}

Endpoint uses one rollout per verified controller-input class. The number of rollouts equals $K_{\rm end}$ if and only if endpoint-equivalent labels share every remaining controller input (Appendix~\ref{app:execution-contract}).

Exhaustive scoring costs $O(M_{\rm elig}T)$. Given scoring classes, real-arithmetic aggregation costs $O(\sum_E T_E+M_{\rm elig})$, or $O(K_{\rm score}T+M_{\rm elig})$ for equal class lengths. Unlike $K_{\rm end}$, $K_{\rm score}$ depends on the scoring population and aggregation inputs.

Residual sorting, interval construction, checks, optimization and certification add costs. Full protection or score materialization remains $O(M_{\rm elig}T)$; rollout and scoring are timed separately.

\section{Experimental Design}
\label{sec:protocol}

We replay weekly replenishment on M5 item--store series, using observed
sales as a proxy for demand. At each weekly review, the simulator places
only the first planned order, due three days later, and carries forward
any outstanding orders. For each eligible share, Naive, Endpoint and
Rank-first use the same forecasts, initial inventory state and controller.
We compare runtime, controller calls and selected candidates.

The M5 replay \cite{MakridakisSpiliotisAssimakopoulos2022} uses Appendix~\ref{app:historical}'s chronological splits. Eligible series have positive training mean and 365 days since first sale. Seed-42 stratification nests 100 forecast, 20 inventory and ten tuning series. Frozen LightGBM models \cite{KeEtAl2017} use lags 1, 7, 14 and 28 and shifted 7/28-day rolling features.

Residuals mature only when targets are observed and are unique by forecast identity, series, origin, target and horizon. Group--horizon pools below 100 records fall back to the global horizon pool or fail. Sorting retains the $W$ newest records and flags shorter pools. Candidates share warm-up state, then evolve separately.

Both selectors use equal-series weighting. In the dense-grid rollout and scoring benchmarks, ties are resolved by a fixed lexicographic order of candidate IDs. The optional $.88$ coverage screen is separate from rank eligibility.

\subsection{Shared capacity allocation}

Training-only sampling excludes all stores of \ICRealExcludedProducts\ exposed products. Portfolios A and B contain ten tuning and ten excluded series, respectively. Allocation reuses frozen horizon-one forecasts and pools. Both conventions use $(\alpha,\gamma)=(.10,0)$, $W\in\{56,112\}$ and shares $.50,.75,.90$ without screening. Training fixes $C_P=.90\sum_{i\in P}\bar y_i^{\rm train}$ and $c_i=\max(\bar y_i^{\rm train},1)$. Each date solves
\begin{equation}
\min_{x\ge0,\,\sum_i x_i\le C_P}\frac1{|P|}\sum_{i\in P}
\frac{\max\{x_i-L_i,\,9(U_i-x_i)\}}{c_i}.
\label{eq:allocation}
\end{equation}
Productwise maxima give exact box robustness. LPs check greedy filling to $q_i=(9U_i+L_i)/10$, ordered by $9/c_i$ then series ID. Selection uses 14 dates and normalized GIS; test cost averages $[(x_i-y_i)_++9(y_i-x_i)_+]/c_i$ over 28 dates.

\subsection{Computation and numerical checks}
\label{sec:reproducibility}

Main rollout timings compare Naive, Endpoint and Rank-first
on unscreened 99/199-label grids with $W=56$ and
$\alpha=.10$, using three fresh processes per method and
grid. Scoring compares the original scorer, Tangent,
+Trace and +zero on four M5 grids (99, 199, 399 and 799
labels) and nine synthetic inputs, with six
position-balanced repeats. Appendices~\ref{app:execution-contract} and~\ref{app:screening-proof} give
execution and numerical details.

The separate series-count replay fixes the 99-label grid and uses nested sets of the first one, three and six lexicographically ordered IDs in the existing ten-series tuning sample. Forecasts, residual pools, warm-ups and review origins 1871 and 1878 are unchanged. Each size uses three fresh processes per method in cyclic position-balanced order, without sharing solved answers or prepared caches. Process time runs from launch to exit, including imports and input/output. This post-hoc replay varies computational scale within the same population.

Synthetic validation uses 30 IID repeats each for Gamma(2,5), Poisson(10) and 60\%-zero Gamma(2,12.5). Each draws 256 training, 56 calibration, 128 selection, 56 final-calibration and 512 test observations. Training mean sets prediction and scale (at least one). At $\alpha=.10$, the 99-share grid has 65 rank-supported shares ($.18$--$.82$) without coverage screening. Strict minima and ascending-share ties precede fresh calibration. Independent $x=0$ decisions use $h=1$, $b=9$ and $q=(L+9U)/10$; both objectives use training scale.

\section{Results}
\label{sec:results}
\subsection{Rank Redundancy and Decision Reuse}

\begin{figure}[!htbp]
\centering
\includegraphics[width=.99\textwidth]{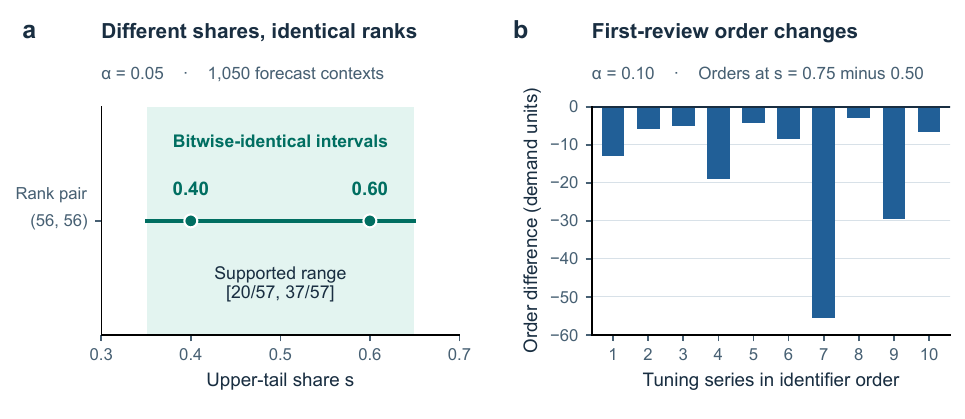}
\caption{Finite-rank redundancy and inventory decisions.
(a) At $n=56$ and $\alpha=.05$, the supported band
$[20/57,37/57]$ maps to rank pair $(56,56)$.
Shares .40 and .60 yield bitwise-identical intervals
across 1,050 tuning contexts.
(b) At $\alpha=.10$, first-review order differences
$\Delta a=a(.75)-a(.50)$ are negative across all ten
tuning series (mean: $-15.006$ demand units), with
all other controller inputs fixed.
Series are ordered by identifier.
OpenAI Codex assisted with visual formatting only.}
\label{fig:idea}
\end{figure}

The 99/199-share grids contain \SubmissionNinetyNineEligible/\SubmissionOneNinetyNineEligible\ eligible labels but only seven rank and endpoint paths. Figure~\ref{fig:idea} shows finite-rank collapse at $\alpha=.05$ and first-review response at $\alpha=.10$. The former gives different GIS/cost labels but identical actions; the latter gives seven endpoint and action paths (Table~\ref{tab:supported-completion}).

\begin{table}[ht]
\caption{Supported shares, $n=56,\alpha=.10$, common ten series (equal-series means). Cov.: empirical coverage; L-miss/U-miss: lower/upper miss rates.}
\label{tab:supported-completion}
\centering\small
\setlength{\tabcolsep}{3pt}
\begin{tabular}{lrrrrrrr}
\toprule
$s$ & $(k_L,k_U)$ & Cov. & L-miss & U-miss & N-width & GIS & N-cost \\
\midrule
0.20 & (53,56) & 0.912 & 0.069 & 0.019 & 5.297 & 15.640 & 34.665 \\
0.32 & (54,56) & 0.933 & 0.048 & 0.019 & 5.313 & 14.913 & 34.652 \\
0.40 & (54,55) & 0.925 & 0.048 & 0.028 & 3.942 & 12.181 & 25.020 \\
0.50 & (55,55) & 0.945 & 0.028 & 0.028 & 3.960 & 11.679 & 25.006 \\
0.60 & (55,54) & 0.927 & 0.028 & 0.046 & 3.225 & 10.098 & 21.224 \\
0.68 & (56,54) & 0.941 & 0.013 & 0.046 & 3.233 & 9.796 & 21.222 \\
0.75 & (56,53) & 0.940 & 0.013 & 0.047 & 2.970 & 9.200 & 19.883 \\
\bottomrule
\end{tabular}
\end{table}

\Needspace{4\baselineskip}
Changing $.50$ to $.75$ changes all \SPReviewCount\ orders beyond tolerance; later reviews include \SPIncreaseCount\ increases. Mean normalized tuning cost falls \SPCostPctReduction\%, with improvement in \SPLowerCostSeriesCount\ of \SPSeriesCount\ series. Both selectors choose $.75$ with or without the $.88$ screen: supported intervals can transmit to actions even when the selectors agree.

Across 90 synthetic repeats, Naive, Endpoint and Rank-first preserve objectives, actions, costs and winners bitwise. Independent $x=0$ contexts satisfy Proposition~\ref{prop:absorption}, giving $K_{\rm act}=K_{\rm end}$. Mean test cost is higher for cost selection under Gamma and zero-inflated demand; Poisson means agree at displayed precision (Table~\ref{tab:closing-synthetic}).
\begin{table}[!htbp]
\centering\small
\setlength{\tabcolsep}{9pt}
\renewcommand{\arraystretch}{1.12}
\caption{Test normalized cost: mean and between-repeat sample standard deviation (SD), with 30 IID repeats per mechanism, training-scale normalization and labels locked before fresh final calibration. The paired column summarizes unrounded differences $d_r=C_{\rm cost,r}-C_{\rm GIS,r}$ for the same 30 pairs. All SDs use $n-1$. Positive differences mean higher cost for the cost selector.}
\label{tab:closing-synthetic}
\begin{tabular}{@{}lrrr@{}}
\toprule
\textbf{Demand} & \multicolumn{2}{c}{\textbf{Normalized cost} $\downarrow$} & \textbf{Paired difference} \\
\cmidrule(lr){2-3}\cmidrule(l){4-4}
 & GIS selector & Cost selector & Cost$-$GIS \\
\midrule
Gamma & 1.604\,{\scriptsize\color[gray]{0.35}(0.142)} & 1.697\,{\scriptsize\color[gray]{0.35}(0.429)} & 0.0927\,{\scriptsize\color[gray]{0.35}(0.3983)} \\
Poisson & 0.623\,{\scriptsize\color[gray]{0.35}(0.060)} & 0.623\,{\scriptsize\color[gray]{0.35}(0.065)} & -0.0001\,{\scriptsize\color[gray]{0.35}(0.0800)} \\
Zero-inflated & 4.224\,{\scriptsize\color[gray]{0.35}(0.534)} & 4.296\,{\scriptsize\color[gray]{0.35}(0.563)} & 0.0720\,{\scriptsize\color[gray]{0.35}(0.2518)} \\
\bottomrule
\end{tabular}
\end{table}

\subsection{Rollout Runtime Comparison}
\label{sec:computation}

Endpoint achieves \SubmissionNinetyNineNaiveEndpointSpeedup$\times$ and
\SubmissionOneNinetyNineNaiveEndpointSpeedup$\times$ process speedups over Naive on
the two grids (Table~\ref{tab:guarded-benchmark}), compared with
\SubmissionNinetyNineNaiveRankSpeedup$\times$ and
\SubmissionOneNinetyNineNaiveRankSpeedup$\times$ for Rank-first. Both reductions
make \NotesReducedCalls{} controller calls (seven paths with six calls each),
compared with \NotesSmallCalls{} and \NotesLargeCalls{} for Naive.

Rank-first reduces interval construction but adds grouping overhead, making it
\SubmissionNinetyNineRankSlowdownEndpointPercent\% and
\SubmissionOneNinetyNineRankSlowdownEndpointPercent\% slower than Endpoint.
Optimization is the largest logged phase in all six Naive processes, while
preprocessing is the largest after Endpoint reuse.

\begin{table}[!htbp]
\centering\small
\setlength{\tabcolsep}{2.5pt}
\renewcommand{\arraystretch}{1.15}
\caption{HiGHS-first rollouts: three fresh processes per cell. Process time
(median [min,max], seconds) runs from launch to exit and includes input
loading, interval construction, input checks, solves, original GIS scoring,
selection and output. Worker time ends before writing output; worker time
and RSS are medians. Ranges show variation across runs. Each controller
call has three LP stages. Bold marks the lowest median or call count
within each grid.}
\label{tab:guarded-benchmark}
\begin{tabular}{@{}lrrrr@{\hspace{10pt}}rrrr@{}}
\toprule
\textbf{Strategy} & \multicolumn{4}{c}{\textbf{99-candidate grid}} & \multicolumn{4}{c}{\textbf{199-candidate grid}} \\
\cmidrule(lr){2-5}\cmidrule(l){6-9}
 & \shortstack{Process\\(s) $\downarrow$} & \shortstack{Worker\\(s) $\downarrow$} & Calls $\downarrow$ & \shortstack{RSS\\(MiB) $\downarrow$} & \shortstack{Process\\(s) $\downarrow$} & \shortstack{Worker\\(s) $\downarrow$} & Calls $\downarrow$ & \shortstack{RSS\\(MiB) $\downarrow$} \\
\midrule
Naive & \begin{tabular}[t]{@{}r@{}}31.21\\{\scriptsize\color[gray]{0.35}[28.37,31.96]}\end{tabular} & 30.09 & 390 & \textbf{281} & \begin{tabular}[t]{@{}r@{}}62.37\\{\scriptsize\color[gray]{0.35}[55.43,74.94]}\end{tabular} & 60.85 & 774 & \textbf{276} \\
\addlinespace[2pt]
Endpoint & \begin{tabular}[t]{@{}r@{}}\textbf{12.26}\\{\scriptsize\color[gray]{0.35}[11.22,12.48]}\end{tabular} & \textbf{10.60} & \textbf{42} & 309 & \begin{tabular}[t]{@{}r@{}}\textbf{18.99}\\{\scriptsize\color[gray]{0.35}[18.56,24.37]}\end{tabular} & \textbf{17.64} & \textbf{42} & 310 \\
\addlinespace[2pt]
Rank-first & \begin{tabular}[t]{@{}r@{}}14.22\\{\scriptsize\color[gray]{0.35}[13.67,14.96]}\end{tabular} & 12.76 & \textbf{42} & 305 & \begin{tabular}[t]{@{}r@{}}23.87\\{\scriptsize\color[gray]{0.35}[22.54,30.39]}\end{tabular} & 22.52 & \textbf{42} & 334 \\
\bottomrule
\end{tabular}
\end{table}

All eight comparisons per grid, using the first Naive repeat as the comparison baseline, preserve minima, complete minimizing sets and winners. GIS uniquely selects $s=\SubmissionNinetyNineGISShare$ and $\SubmissionOneNinetyNineGISShare$. Cost selects $\SubmissionNinetyNineCostShare$ and $\SubmissionOneNinetyNineCostShare$ from \SubmissionNinetyNineCostTies\ and \SubmissionOneNinetyNineCostTies\ ties. Maximum absolute differences in orders, states, objectives and realized costs are zero under the registered tolerance checks.

With the nominal grid fixed at 99 labels, Endpoint's speedup over Naive
falls from \ReviewEndpointSpeedupOne$\times$ on one series to
\ReviewEndpointSpeedupSix$\times$ on six (Table~\ref{tab:series-scaling}).
\begin{table}[!htbp]
\centering\small
\setlength{\tabcolsep}{10pt}
\renewcommand{\arraystretch}{1.12}
\caption{Nested sets of 1, 3 and 6 series from the same M5 tuning sample.
Each cell shows process time in seconds over three fresh processes:
median (lowest in bold), with [min,max] in gray. This batch is separate
from Table~\ref{tab:guarded-benchmark}; ranges show variation across runs.}
\label{tab:series-scaling}
\begin{tabular}{@{}lccc@{}}
\toprule
\textbf{Strategy} & \multicolumn{3}{c}{\textbf{Number of tuning series}} \\
\cmidrule(l){2-4}
 & \textbf{1} & \textbf{3} & \textbf{6} \\
\midrule
Naive & \begin{tabular}[t]{@{}c@{}}22.58\\{\footnotesize\color[gray]{0.35}[21.68, 22.64]}\end{tabular} & \begin{tabular}[t]{@{}c@{}}29.37\\{\footnotesize\color[gray]{0.35}[28.70, 29.89]}\end{tabular} & \begin{tabular}[t]{@{}c@{}}40.75\\{\footnotesize\color[gray]{0.35}[39.71, 44.87]}\end{tabular} \\
\addlinespace[3pt]
Endpoint & \begin{tabular}[t]{@{}c@{}}\textbf{7.00}\\{\footnotesize\color[gray]{0.35}[5.99, 7.37]}\end{tabular} & \begin{tabular}[t]{@{}c@{}}\textbf{11.79}\\{\footnotesize\color[gray]{0.35}[11.43, 13.51]}\end{tabular} & \begin{tabular}[t]{@{}c@{}}\textbf{21.35}\\{\footnotesize\color[gray]{0.35}[19.97, 21.63]}\end{tabular} \\
\addlinespace[3pt]
Rank-first & \begin{tabular}[t]{@{}c@{}}7.07\\{\footnotesize\color[gray]{0.35}[6.48, 7.07]}\end{tabular} & \begin{tabular}[t]{@{}c@{}}13.93\\{\footnotesize\color[gray]{0.35}[13.41, 14.44]}\end{tabular} & \begin{tabular}[t]{@{}c@{}}24.06\\{\footnotesize\color[gray]{0.35}[24.04, 24.73]}\end{tabular} \\
\bottomrule
\end{tabular}
\end{table}

In a matched replay of three tuning series, two reviews and a
\WindowSensitivityGrid-label grid, the \WindowSensitivityCommon{} labels
eligible under both window caps form \WindowSensitivityShortClasses{}
controller-input classes at $W=\WindowSensitivityShortCap$ and
\WindowSensitivityLongClasses{} at $W=\WindowSensitivityLongCap$.
On the respective full eligible grids, Endpoint's speedup over Naive falls
from \WindowSensitivityShortSpeedup$\times$ to \WindowSensitivityLongSpeedup$\times$
(ratio of medians, three fresh processes per method and cap).
Within each cap, both methods return the same minima, all minimizing labels
and the same winners.

\subsection{Certified Scoring Efficiency}
\label{sec:screening-results}
\label{sec:integrated-results}

This benchmark measures scoring alone, separately from rollout reuse, so its speedups do not combine into a measured end-to-end speedup. On saved M5 scoring inputs, Tangent is slower at 99 shares but faster on the three larger grids. At $\alpha=.10$, the \FinalNominalGrids-share grids have \FinalEligibleCounts\ eligible labels in \GISClassCount\ scoring-input classes across \GISContextCount\ contexts from three tuning series. Table~\ref{tab:integrated} also includes nine synthetic inputs with gaps, ties, and one or eight classes.

Full-score checks confirm exact selection on four M5 and nine synthetic inputs. Tangent needs one Reference call per M5 grid, but root equality tests find no aliases and increase median runtime. On zero-penalty full ties, equality tests reduce 120 calls to 1--8 representatives; Trace achieves \NotesTraceSpeedupMin--\NotesTraceSpeedupMax$\times$.

\begin{table}[!htbp]
\centering\small
\setlength{\tabcolsep}{5pt}
\renewcommand{\arraystretch}{1.08}
\caption{\hspace{.25em}Complete GIS selection: median ms over six position-balanced repeats per input. Original: exhaustive original scoring ($M$ calls). Numbers in the M5 row labels denote nominal candidate-grid sizes; other rows are synthetic inputs. Trace and zero extend Tangent. Class patterns: one (1), uniform eight (U), skewed eight (S). $Q$: original scorer calls for Tangent (T) and both equality variants (eq.). Bold marks the lowest recorded time median in each row, not statistical significance.}
\label{tab:integrated}
\begin{tabular}{@{}lrrrrrr@{}}
\toprule
\textbf{Workload} & \multicolumn{4}{c}{\textbf{Selection time (ms)} $\downarrow$} & \multicolumn{2}{c}{\textbf{Scorer calls} $Q$} \\
\cmidrule(lr){2-5}\cmidrule(l){6-7}
 & Original & Tangent & +Trace & +zero & T & eq. \\
\midrule
M5 99 & \textbf{11.76} & 13.16 & 13.36 & 13.38 & 1 & 1 \\
M5 199 & 23.01 & \textbf{15.10} & 15.39 & 15.38 & 1 & 1 \\
M5 399 & 47.42 & \textbf{19.32} & 19.58 & 19.35 & 1 & 1 \\
M5 799 & 92.88 & \textbf{27.09} & 27.45 & 27.62 & 1 & 1 \\
\midrule
Wide (1) & 18.25 & \textbf{4.71} & 5.01 & 4.82 & 2 & 2 \\
Wide (U) & 18.22 & \textbf{6.08} & 6.22 & 6.28 & 2 & 2 \\
Wide (S) & 18.05 & 6.37 & 6.45 & \textbf{6.35} & 2 & 2 \\
\midrule
Near ties (1) & 18.09 & \textbf{11.44} & 11.49 & 11.53 & 18 & 18 \\
Near ties (U) & 18.11 & 12.94 & \textbf{12.93} & 12.96 & 18 & 18 \\
Near ties (S) & 17.88 & \textbf{12.91} & 13.13 & 13.18 & 18 & 18 \\
\midrule
All ties (1) & 17.81 & 38.86 & 1.80 & \textbf{1.71} & 120 & 1 \\
All ties (U) & 18.02 & 40.04 & \textbf{5.32} & 5.48 & 120 & 8 \\
All ties (S) & 18.24 & 40.97 & 5.51 & \textbf{5.39} & 120 & 8 \\
\bottomrule
\end{tabular}
\end{table}

\Needspace{8\baselineskip}
\subsection{Extension to Shared Capacity}

Table~\ref{tab:singlepdf-applications} reports two ten-product portfolios from the same M5 population.

\begin{table}[!h]
\centering\small
\setlength{\tabcolsep}{3pt}
\caption{Unscreened shared capacity allocation. GIS/cost selection gives identical shares, test actions and costs. A/B: ten tuning/ten selector excluded products.}
\label{tab:singlepdf-applications}
\begin{tabular}{lrrrr}
\toprule
Convention & $W$ & Share & Portfolio A & Portfolio B \\
\midrule
rank-only & 56 & .75 & 3.234 & 3.799 \\
standard+support & 56 & .90 & 3.069 & 3.810 \\
rank-only & 112 & .90 & 3.105 & 3.799 \\
standard+support & 112 & .90 & 3.105 & 3.799 \\
\bottomrule
\end{tabular}
\end{table}
\FloatBarrier

Reused and Naive allocations agree. At $W=56$, changing
the supported share from .50 to .75 alters \ICAllocPairChanged\ of \ICAllocPairMembers\
tuning allocations. Binding capacity absorbs some
individual changes, but complete paths remain distinct.

Both selectors choose .75 under rank-only and .90 under
standard+support, which admits .90 through $L=0$.
At $W=112$, both conventions select .90 and produce
the same test costs.

\section{Discussion}

The practical value of reuse depends on where computation is spent. CALQA ranks forecast ensembles from summaries and rechecks a shortlist \cite{LiuEtAl2026CALQA}; our target is exact selection on the full eligible grid. Like Gap Safe screening \cite{NdiayeEtAl2017GapSafe}, we certify exclusions, but our GIS bounds act on blocks of nominal interval labels rather than variables in a sparse model. The relevant benefit is therefore not grid compression by itself, but the amount of controller or scoring work avoided after verification overhead is included.

Forecast-driven retail replenishment illustrates when this trade-off is favorable. Different uncertainty configurations can produce identical inputs to the inventory controller, allowing a deterministic rollout to be shared without discarding label-specific GIS weights or tie priority. In the M5 replenishment simulation, Endpoint reuse reduced controller calls from \NotesSmallCalls{} and \NotesLargeCalls{} to \NotesReducedCalls{} on the 99- and 199-candidate grids, respectively, and achieved process wall-time speedups of \SubmissionNinetyNineNaiveEndpointSpeedup$\times$ and \SubmissionOneNinetyNineNaiveEndpointSpeedup$\times$ over Naive (Table~\ref{tab:guarded-benchmark}). Rank-first constructed fewer interval paths and made the same number of controller calls as Endpoint, but its grouping and verification overhead made it slower on both grids. In the separate series-count experiment, Endpoint saved the same fraction of controller calls, while its speedup fell from \ReviewEndpointSpeedupOne$\times$ on one series to \ReviewEndpointSpeedupSix$\times$ on six as preprocessing and input checks took longer (Table~\ref{tab:series-scaling}).

Certified scoring exhibits the same cost--benefit pattern (Table~\ref{tab:integrated}). Bounds avoided almost all full scoring on the M5 grids, but checks outweighed the savings on the smallest grid. Under full ties, bounds cannot exclude minimizers. Verified equality saved repeated scoring in synthetic zero-penalty cases, but found no aliases in the M5 snapshots. Certification is therefore most useful when exclusion checks are cheap relative to full scoring or when exact aliases are common; on a small grid, its bookkeeping can cost more than it saves.

Reuse also has an operational boundary. Equal complete inputs imply equal rollouts, but merely belonging to the same finite-rank support does not. The shared-capacity experiments show that different supported intervals can alter allocations, so a controller-facing equality check remains necessary even when the conformal construction appears redundant. This distinction becomes more important in larger systems, where coupling through capacity or other shared constraints can propagate small interval differences across products.

\section{Limitations}
\label{sec:limitations}

The single-period result requires a common state and continuous orders. Equal first orders alone do not establish rolling-path equivalence. The capacity model uses sales as demand and omits carryover, lead times and pipeline. M5 outcomes through day 1941 were previously exposed, which product exclusions cannot undo. Cost selection does not consistently lower synthetic test costs, and the study is a replay rather than prospective operational validation.

Rank support establishes numerical eligibility, not coverage. Marginal coverage concerns repeated samples rather than each product or date, and does not establish joint coverage or worst-case box cost. GIS compares share-dependent quantile targets rather than inventory costs. Statistical neutrality requires preservation of selected labels and all downstream inputs, outputs and recalibration for every allowed input and random draw. Computational reuse itself adds no coverage or policy guarantee \cite{YangKuchibhotla2025Selection,ZengEtAl2025TuningBias}.

Certification depends on the arithmetic and data conditions in Section~\ref{sec:certified-selection}. Rounding changes affect score equality, while solver changes can affect rollout equality.

\section{Conclusion}

This paper addresses repeated optimization in asymmetric conformal inventory planning by identifying when nominal tail-allocation labels induce the same complete computational problem. Endpoint and Rank-first reuse verified rollouts at different stages of interval construction, while certified GIS scoring retains label-specific weights and tie rules. Under the stated input, determinism, and floating-point conditions, the resulting computation preserves the original minimum, every minimizing label, and the prescribed winner.

The M5 replays show that Endpoint can remove most controller calls and deliver substantial process speedups, but also that Rank-first grouping and numerical certification are worthwhile only when their checks cost less than the work they avoid. The shared-capacity results reinforce the central practical rule: reuse must be certified at the controller-input level, because different supported intervals can still change decisions. Larger product portfolios, more review epochs, and incremental checks for updating residual pools are natural computational extensions. A prospective study using live inputs, without placing orders, would be needed to evaluate planning deadlines, projected costs, and service levels beyond the present simulation evidence.

\paragraph{AI-assisted preparation.}
OpenAI Codex~\cite{OpenAICodex2026} was used to assist with grammatical editing, language clarity, and visual formatting of Figures 1 and 2, including layout, typography, and presentation refinements. The underlying methodology, experimental data, numerical results, and scientific interpretations were determined and verified by the authors. The authors take full responsibility for the manuscript and its contents.

\appendix
\section{Additional Methods and Validation}

\subsection{Experimental and execution details}
\label{app:historical}
\label{app:execution-contract}

\paragraph{M5 chronology.}
Training, tuning, final calibration and testing use days 1--1857, 1858--1885, 1886--1913 and 1914--1941, respectively. Selection fits on training data, calibrates on 1858--1871 and evaluates on 1872--1885 (review origins 1871 and 1878). After selection, we refit through day 1885 for final-calibration forecasts. LightGBM uses learning rate $.05$, 300 trees, 31 leaves and minimum child size 20. The shared seasonal-naive warm-up uses training-only $b/(b+h)$ protection-error quantiles.

\paragraph{Shared inputs.}
Beyond the controller inputs in Section~\ref{sec:reduction}.2, rollout keys retain forecast and calibration order, residual identities and values, ordered endpoint and demand-scenario paths, controller rules, solver order and tolerances, data types and execution environment. Hash matches require exact content checks.

\paragraph{Solver stages.}
The hierarchy in Section~\ref{sec:model} tries SCIPY/HiGHS, CLARABEL and SCS in order, restarting at the primary stage on fallback. Later stages cap earlier objectives at $v+a+r|v|$ for optimum $v$, clipping the secondary value at zero first. HiGHS and CLARABEL use $a=10^{-7}$, $r=10^{-6}$ and residual thresholds $10^{-7}$ and $10^{-8}$, respectively. SCS uses $a=10^{-5}$, $r=10^{-4}$ and threshold $10^{-5}$. Objectives are unscaled. Balance, nonnegativity, scenario costs and primary limits are checked in their own units; the secondary-limit residual is diagnostic only.

\paragraph{Synthetic scoring inputs.}
Each input has 120 labels and 32 contexts in four equal series. Class sizes are $(120)$, eight groups of 15, or $(64,8,8,8,8,8,8,8)$. Class $c$ uses $(L,U)=(4c,4c+1)$. Wide gaps and near ties alternate outcomes $4c-1$ and $4c+2$ and use shares $(i+1)/121$ and $1/2+(2i-119)/200000000$, respectively, for $i=0,\ldots,119$. Full ties use wide-gap shares and $y=4c+1/2$.

\subsection{Structural and selection-preservation proofs}
\label{app:selection-proof}
\paragraph{One-period transmission.}
\begin{proposition}[One-period transmission and absorption]
\label{prop:absorption}

Let $\gamma=0$, fix $\alpha$, and take $s_1<s_2$. Assume the candidates share forecasts, positive scales, ordered residual pools and a rank rule (rank-only, standard+support, or rank clipping). Let $0\le L_i\le U_i$ be finite, with common inventory position $x$ and costs $h,b>0$. Orders are continuous and nonnegative, without capacity, batches, or fixed fees. Then
\[
L_1\ge L_2,\quad U_1\ge U_2.
\]
If the endpoint pairs differ, $q_1^*>q_2^*$, and
\[
a_1^*=a_2^*\quad\Longleftrightarrow\quad x\ge q_1^*.
\]
Equal endpoint pairs give equal actions for any $x$. For independent contexts with $x=0$, $K_{\rm act}=K_{\rm end}$.

\end{proposition}
\begin{proof}
By Eq.~\eqref{eq:rank}, $k_L$ is nondecreasing and $k_U$ nonincreasing in $s$. Ordered residuals give the endpoint inequalities, also after rank clipping or the standard+support rule in Section~\ref{sec:model} ($L=0$ for a missing lower rank; no infinite $U$). Positive weights in Eq.~\eqref{eq:target-action} give $q_1^*>q_2^*$ for distinct endpoint pairs.

For $x<q_1^*$, $a_1^*=q_1^*-x>\max\{0,q_2^*-x\}=a_2^*$; otherwise both are zero. Equal endpoints give equal orders. At $x=0$, $a_i^*=q_i^*\ge0$ in every context, so $K_{\rm act}=K_{\rm end}$.
\end{proof}

\paragraph{Proof of Proposition~\ref{prop:hierarchical-preservation}.}
Let $r^*=\min_{s\in\mathcal A}R(s)$. The eligible labels start unresolved in $\mathcal U$; splitting leaves them there. Resolved labels enter one disjoint set: evaluated $\mathcal E$, aliased $\mathcal V$ or excluded $\mathcal X$. Each alias maps directly to an evaluated representative with a certified bitwise-equal score. For every $s$ in an excluded block $B$,
\[
R(s)\ge\kappa_B>\mathrm{best}\ge r^*.
\]
The tree is finite: surviving roots are tested at most once, and each singleton has at most one enclosure attempt, reinsertion and evaluation. A failed root test leaves labels unresolved. By strict exclusion, every minimizer is in $\mathcal E$ or $\mathcal V$ (empty without equality reuse), with its correct score. Repeated shares retain distinct IDs; $+0$ and $-0$ tie numerically. The original tie order selects the winner and the returned score has that label's bits.

\paragraph{Trace sufficiency.}
A guarded class shares $w_i,a_i,b_i$, row order, groups, masks, scales and subsequent arithmetic. The positive denominators $d_L$ and $d_U$ are nonincreasing and nondecreasing, respectively, so $\operatorname{RN}(a_i/d_L(s))$ is nondecreasing and $\operatorname{RN}(b_i/d_U(s))$ nonincreasing. Both quotient arrays match throughout if they match bitwise at the extremes: zero numerators keep their signs and positive numerators cannot give negative values. Shared arithmetic then returns identical score bits, also for the exact componentwise zero test. Nonfinite or unsupported paths receive no certificate. Equal scores alone do not establish equal traces.

\subsection{Enclosing the original floating-point scorer}
\label{app:screening-proof}

Under the contract in Section~\ref{sec:certified-selection}, let $u=2^{-53}$, $\delta=2^{-1074}$, $f=1-u$, $g=1+u$, with $F_{\max}$ the largest finite binary64 value. Series sizes $n_j$ and count $J$ are exact, with $n_ju,Ju\le1/1024$. The Reference computes
$w_i=\operatorname{RN}(U_i-L_i)$,
$a_i=\max\{\operatorname{RN}(L_i-y_i),0\}$, and
$b_i=\max\{\operatorname{RN}(y_i-U_i),0\}$.
Nonzero components must be normal. Once rounded from exact nominal products, $d_L,d_U$ must be normal and in $(0,1]$. Unit-scale division is exact. The guard $Z=\sum_i(w_i+a_i/d_L+b_i/d_U)\le F_{\max}/64$ prevents overflow. The implementation checks the Reference source and library builds (NumPy 2.3.5, pandas 2.3.3); unsupported paths use the Reference.

\paragraph{Accumulation bound.}
For $n$ nonnegative binary64 terms with exact sum $S\ge2^{-1022}$, $nu\le1/1024$ and $4S\le F_{\max}$, the Kahan sum $s_i$ and compensation $c_i$ satisfy
\[
|s_i-P_i|\le32iuS,\qquad |c_i|\le16uS.
\]
With exact partial sum $P_i$ and next term $v$, write
$y=v-c+e_1$, $t=s+y+e_2$, $d=t-s+e_3$, and $c'=d-y+e_4$.
Induction gives $|s|\le33S/32$, $|c|\le S/64$, and $\delta\le2uS$. Using
$|\operatorname{RN}(z)-z|\le u|z|+\delta$,
we obtain $|e_{1:4}|\le(4,5,6,5)uS$, with intermediates below $4S$.
Since $c'=e_2+e_3+e_4$ and
$s'-P_i=s-P_{i-1}-c+e_1+e_2$,
the compensation bound is $16uS$ and the error increment is at most $25uS\le32uS$. Zero initialization completes the induction. Zero sums are exact, and subnormal compensation is allowed.

\paragraph{Class coefficients.}
For $X\in\{w,a,b\}$, let $X_j=\sum_{i\in j}X_i$ exactly and $\gamma_J=Ju/(1-Ju)$. Define
\[
C_X^-=\frac{f^5(1-\gamma_J)}{J}
\sum_j\frac{(1-32n_ju)X_j}{n_j},
\qquad
C_X^+=\frac{g^5(1+\gamma_J)}{J}
\sum_j\frac{(1+32n_ju)X_j}{n_j}.
\]
The exact enclosure endpoints are
\[
\max\{0,C_w^-+C_a^-/d_L+C_b^-/d_U-3\delta\},
\qquad
C_w^++C_a^+/d_L+C_b^+/d_U+3\delta.
\]
Normal nonzero components and $d_L,d_U\le1$ give normal positive row values, with at most three rounding factors. The $Z$ guard bounds inner and outer sums. Kahan contributes $1\pm32n_ju$; group division adds a fourth factor and $\delta$. The outer sum is a binary-addition tree on nonnegative terms, giving $1\pm\gamma_J$ (subnormal additions are exact). Final division adds a fifth factor and $\delta$, for an absolute allowance of $3\delta$ since $g(1+\gamma_J)\le2$.

Bounds use exact fractions of rounded inputs, with conversion checked and rounded outward. Failed containment checks stop certification.

\paragraph{Block range.}
At the extreme shares $p=s_-$ and $q=s_+$, monotone denominators and nonnegative coefficients give Eq.~\eqref{eq:block-separable}. For exact totals $W=\sum_iw_i$, $A=\sum_i a_i$ and $B=\sum_i b_i$,
\[
Z(s)\le Z_B^+=W+A/d_L(q)+B/d_U(p).
\]
The check $Z_B^+\le F_{\max}/64$ certifies the block range; the extreme denominators also determine normality. Failed checks require splitting or fallback. Data checks precede pruning.

\paragraph{Convex strengthening.}
Normal exact nominal products give
$d_L(s)\le g\alpha(1-s)$ and
$d_U(s)\le g\alpha s$.
Thus
$\psi(s)=D+a/(1-s)+b/s\le R(s)$,
with $D=C_w^- -3\delta$,
$a=C_a^-/(g\alpha)$, and
$b=C_b^-/(g\alpha)$.
Since $a,b\ge0$, $\psi$ is convex, including when penalties are zero. At $t=(p+q)/2$,
\[
\psi(s)\ge\psi(t)+\psi'(t)(s-t),
\qquad
L_{\rm tan}=\max\{0,\min_{z\in\{p,q\}}
[\psi(t)+\psi'(t)(z-t)]\}.
\]
The strengthened key is $\max(L_B,L_{\rm tan})$ and requires no square root. A subnormal exact product may round to normal, so rounded normality alone supports only the separable bound. The block upper endpoint is
$C_w^++C_a^+/d_L(q)+C_b^+/d_U(p)+3\delta$.

\FloatBarrier
\section*{Reproducibility and Data Availability}
The M5 retail sales data are public \cite{MakridakisSpiliotisAssimakopoulos2022}. Public scripts are available at \url{https://github.com/jizeli-hub/avoiding-repeated-optimization-in-conformal-inventory-planning}. With access to the saved run records, readers can recompute the wall-time speedups in Tables~\ref{tab:guarded-benchmark} and~\ref{tab:series-scaling} and the window timing comparison, and check recorded selection agreement.
\section*{Competing Interests}
The authors have no competing interests to declare that are relevant to the content of this article.
\bibliographystyle{plainnat}
\bibliography{references}
\end{document}